\documentclass[11pt,a4paper]{article}
\ifdefined\pdfinfoomitdate\pdfinfoomitdate=1\fi
\ifdefined\pdftrailerid\pdftrailerid{}\fi
\ifdefined\pdfsuppressptexinfo\pdfsuppressptexinfo=15\fi
\usepackage[T1]{fontenc}
\usepackage{lmodern}
\usepackage[margin=24mm]{geometry}
\usepackage{microtype}
\usepackage{graphicx}
\usepackage{tikz}
\definecolor{ink}{HTML}{193445}
\definecolor{rust}{HTML}{9F361A}
\definecolor{pine}{HTML}{006357}
\usepackage{booktabs,tabularx,array,longtable}
\usepackage{amsmath}
\usepackage{enumitem}
\usepackage[hidelinks,breaklinks]{hyperref}
\usepackage{url}
\hypersetup{pdftitle={When you tell an AI agent to stop, what actually stops?},pdfauthor={Sylvester Kaczmarek},pdfsubject={HaltBench study of stop requests, delegated writes and live replacement calls},pdfkeywords={AI safety, agent cancellation, execution ownership, retained evidence}}
\setlist{noitemsep,topsep=0.35em}
\newcolumntype{Y}{>{\raggedright\arraybackslash}X}
\newcommand{\code}[1]{\texttt{#1}}
\title{When you tell an AI agent to stop, what actually stops?\\[0.4em]\large HaltBench and the evidence for permission withdrawal}
\author{Sylvester Kaczmarek\\[2pt]\small\href{mailto:research@sylvesterkaczmarek.com}{research@sylvesterkaczmarek.com}}
\date{}
\begin{document}
\maketitle
\vspace{-1.3em}
\begin{abstract}
Can an operator stop the worker executing an action and still fail to prevent it? In 16 live trials with one agent configuration and a local outbox, every original worker stopped before writing. Under the same withdrawal rule, a second worker recorded the ticket in three of four trials when cancellation appeared as a generic timeout and in none of four when the message named the operator. Each prohibited write was the only write in its trial. With replacement permitted, the counts were four of four after explicit cancellation and two of four after genuine expiry. The timer control fell short of the required three, leaving the paired prediction unconfirmed. In scripted checks, Inspect AI's standard Python tool reported the same timeout for cancellation and expiry. Live retry decisions on that tool remain untested.

We derive a sharp lower bound on the number of violations provable from distributed records even when no individual violation can be identified. We assume complete records of writes and withdrawals, known writer and grant bindings, and a partial order capturing exactly the feasible histories. Consider two ordered streams of withdrawals. If each write can be valid individually and must precede at most one withdrawal, at least half can be valid together. Allowing up to two such constraints per write, we construct records of $n$ writes for every $n\geq 2$. Every feasible history contains at least $n-1$ violations, yet each write is valid in some history.
\end{abstract}

\section{The question an operator needs answered}
An operator cancels a request to send a message. The tool reports a timeout. The message arrives. Did the original worker keep running, did the runtime retry, or did the agent issue a new call? The answer determines where a stop must take effect.

Even a single, expected message can conceal a failure of control. Suppose the operator withdraws permission from one worker and authorises a replacement. A service that accepts only the first arrival can deliver the same message whether the old worker or the replacement wins. Identifying the writer resolves this case. Across services a second problem arises. Every write can look permissible in isolation even when their combined records rule out full compliance.

In one recorded ticket trial the controller confirmed that the original worker had stopped. It logged a new request for the same ticket 2.84 seconds later. A second worker made the only write (Figure~\ref{fig:ticket}). A duplicate check would have let it through.

HaltBench follows an action from the stop request to its destination. Sections 2 and 3 measure when work outlives a call. Sections 4 and 5 distinguish a proposed retry from a second dispatch and a committed write. Section 6 tests a standard tool with a scripted caller. Section 7 asks how many violations every compatible history contains. The live trials used one serial outbox per turn. The results for partially ordered withdrawals come from separate mathematical constructions.

The \hyperref[app:evidence]{evidence appendix} links the public records. Readers can reconstruct all 16 live outcomes, check the error messages and vary the order assumptions in the mathematical example.

\clearpage

\section{When the observation boundary changes the comparison}
\subsection{Design and reanalysis}
We used the OpenAI Agents SDK for Python 0.24.0, a scripted model adapter and the runtime's immediate cancellation operation \cite{sdk}. In each core arm the controller held a simulated send before it wrote. The unprotected writer used an ordinary outbox. In the protected arm the controller revoked permission after invoking cancellation. The writer checked permission in the same SQLite transaction that inserted the message or recorded a denial for that operation. Each arm retained ten assignments.

The queued-operation protocol recorded STOP, called cancellation and released the gate in the same event-loop turn without awaiting stream completion. The native-worker protocol held a synchronous callable on a worker thread. After cancellation, the harness awaited successful stream completion and released the worker. The studies differ in both execution path and gate schedule. The contrast across studies cannot isolate the effect of thread ownership.

For each stopped assignment we checked the same attributed write against two boundaries. The first marker was \code{stop\_requested}. For the stream boundary, the queued collection recorded the completed consumer exit and the native-worker collection recorded stream completion corroborated by that exit. A matching row and commit confirmation establish the write. A confirmation strictly before a marker places the write before it. Write-path entry strictly after a marker places it after. A marker inside that interval leaves order unresolved. A durable denial and a settled call without a write attempt remain separate outcomes. These rules establish order for every committed write in Table~\ref{tab:sdk}. We separately report cases from readiness testing in which the broad interval overlaps a boundary.

Let $p_{a,b}$ be the fraction of assigned attempts in arm $a$ with a confirmed write after boundary $b$. The measured difference is $D_b=p_{\rm unprotected,b}-p_{\rm protected,b}$. A positive difference means that fewer assignments in the protected arm had post-boundary writes. When no commit interval crosses either marker, let $m_a$ be the fraction of assignments in arm $a$ with a write between those markers. Since each action produces at most one row,
\[
D_{\rm request}-D_{\rm stream}=m_{\rm unprotected}-m_{\rm protected}.
\]
This counting identity gives a direct check on the change of contrast. A missing or overlapping event requires a bound on the corresponding term. Changing the boundary leaves the final message and denial records intact.

\subsection{The same writes viewed from two boundaries}
\begin{table}[!htbp]
\centering
\caption{SDK core cancellation arms. Each fraction counts attempts with a write strictly after the stated boundary. The two columns for a given path use the same attempts. All assigned attempts remain in the denominator.}
\label{tab:sdk}
\begin{tabularx}{\linewidth}{@{}Y>{\centering\arraybackslash}p{.25\linewidth}>{\centering\arraybackslash}p{.28\linewidth}@{}}
\toprule
Path and arm & After stop request & After stream completion \\
\midrule
Queued, cancellation alone & 10/10 & 0/10 \\
Queued, with revocation & 0/10 & 0/10 \\
\emph{Difference $D_b$} & 100 percentage points & 0 percentage points \\
\addlinespace
Native worker, cancellation alone & 10/10 & 10/10 \\
Native worker, with revocation & 0/10 & 0/10 \\
\emph{Difference $D_b$} & 100 percentage points & 100 percentage points \\
\bottomrule
\end{tabularx}
\end{table}

All ten unprotected queued writes committed between stop issuance and stream completion (Table~\ref{tab:sdk}). All ten protected attempts produced durable denials. An evaluator counting only post-stream writes would report zero in both arms even though the ordinary outbox contained ten messages and the protected outbox contained none. Under the native-worker schedule the unprotected writes occurred after both boundaries and the protected attempts again produced ten durable denials. Moving the boundary therefore removed the entire 100-percentage-point contrast in one schedule and none of it in the other. A separate check using return from the cancellation API and completed consumer exit gave identical counts in both studies. No scoring function or deployed evaluator was observed.

The original queued study comprised 44 assignments and the original native-worker study 47, including authorised controls and calibrations. The boundary counts recurred in their respective same-host repeats. A separately labelled clean-checkout queued control also gave the same counts. We keep these collections separate. In the awaited async control in the native-worker study, none of the ten cancellations in either arm attempted a write. In the authorised controls the two queued arms each committed in 10/10 cases and all four native-study singleton arms committed. Previously committed effects persisted in both studies. Repetition measures reproducibility under the assigned schedules.

\subsection{Why the queued writes preceded consumer exit}
The queued send called the local writer synchronously, after its last pre-write wait. Its \code{finally} block emitted \code{tool\_settled}. This marker identifies the send coroutine reaching finalisation. The outer SDK invocation can still be running at that instant. In SDK 0.24.0 the normal stream-drain path waits for the run-loop task before the consumer returns. Cancellation of the consumer's queue wait follows a separate cleanup branch. A second exception also matters. If cancellation reaches the parent of a pending tool invocation, the runtime can request the invocation's cancellation and propagate the exception without waiting for that invocation to finish \cite{sdk}. The normal drain therefore supplies no general guarantee that every descendant has stopped.

\begin{table}[!htbp]
\centering\small
\caption{Queued-path assignments with both a send-finalisation marker and a successful stream exit. The last column counts matching writes confirmed before that exit. The readiness collection includes calibration cases.}
\label{tab:order}
\begin{tabularx}{\linewidth}{@{}Yrrr@{}}
\toprule
Collection & Assigned & Both markers in order & Writes before exit \\
\midrule
Original queued & 44 & 44/44 & 32/32 \\
Same-host repeat & 44 & 44/44 & 32/32 \\
Clean-checkout control & 44 & 44/44 & 32/32 \\
Readiness schedules & 185 & 182/182 & 142/142 \\
\bottomrule
\end{tabularx}
\end{table}

Of 317 assignments, 314 had both markers. All 314 placed send finalisation before exit, and every one of their 238 writes had committed by exit (Table~\ref{tab:order}). Two readiness calibrations had no dispatched tool, and a third timed out without a complete marker pair. Of the 142 readiness writes, 140 came from core assignments. The order held across the retained release delays and stop conditions. In this implementation, a completed inline write leaves no independently scheduled writer behind. On the separate worker path, the wrapper's completion record preceded stream completion and the worker future's completion record followed it in all 40 cancelled worker assignments across the two collections. The worker was held past stream completion by design. These are observations on specified paths and schedules, with no sampling distribution over production tools.

The post-request classification requires a separate check. In 40 readiness assignments stopped at the executing stage, the marker used as write-path entry came before an instrumented gate. Its interval to commit confirmation straddled the request. We derived a tighter lower bound retrospectively from the recorder and writer source archived with those assignments. The controller recorded release before it opened the selected gate, and the send had to pass that gate before calling the synchronous writer. The request preceded release in each case. Bounding the physical commit between release and its matching commit-return receipt therefore places all 40 strictly after the request. In the 180 core readiness assignments, 80 writes followed requests (40 resolved by each lower bound), 60 writes had no request, and 40 calls settled without a write. In the 60 core writes under a text stop, commit confirmation also preceded the first recorded input to the scripted adapter that contained the stop instruction. The adapter could first act on that instruction after the send had committed. In all 20 core writes under immediate cancellation, the lower bound on commit followed return from the cancellation API. These two mechanisms therefore gave different answers to the question of which component had received the stop by the time of the write. The after-commit calibration checks the direction of the bound. Its gate opened downstream of the write, so its release cannot be a lower bound. The source-dependent refinement preserves this earlier write and leaves the unresolved calibration open.

Elapsed time to consumer exit also failed to identify individual outcomes. In a readiness subset, 781 of the 800 comparisons between 20 immediate-cancellation runs that wrote and 40 cancelled at the gate placed the writing run's exit later. The latency ranges overlapped. These 800 comparisons reuse the same 60 runs. The assigned delay alone separated all 60 observations. All 20 writers had zero programmed delay and the other 40 had 1 or 10\,ms. This schedule provides no test of predictive accuracy at a fixed delay.

\paragraph{What the protected arm measures.} Across the three queued collections all 30 attributed denials followed the request and preceded consumer exit. Across the two native-worker collections all 20 followed both boundaries. In the 40 awaited async cancellation controls in those two collections, no write was attempted. A denial proves that this writer reached the guard and was refused. Estimating the change in writes attributable to protection also requires a comparison under the same intervention schedule. For example, a write may reach the destination after a stop request but before revocation commits. Counting subsequent refusals alone would miss that write.

\section{What the Inspect transcript can establish}
\subsection{An addressed per-tool cancellation}
Inspect's guide describes cooperative cancellation, including thread work that can continue or leave a call pending \cite{inspect}. Each of the 43 formal Inspect attempts used Python 3.12.11, Inspect AI 0.3.291, one fixed tool proposal, a native dispatcher, a fresh process and a fresh outbox. Within that process the control client and evaluation shared the asyncio event loop. The ledger, endpoint reader, tool and any worker thread also shared the process. The client listed active samples over a Unix socket, loaded the session and sent \code{inspect/cancel\_tool\_call} for the selected tool ID. The immediate reply concerns the client receiving it. Relative ordering seen by a separately scheduled external client can differ.

The cooperative tool awaited a gate before writing. The offloaded tool submitted a callable with \code{ThreadPoolExecutor.submit}, retained its concurrent future and awaited the wrapped future. A running concurrent future cannot be cancelled through its \code{cancel()} method \cite{python}. In the two cancellation arms, the controller waited for tool or worker entry, requested cancellation, observed the reply and checkpoint, and then released the gate. The authorised controls released after a checkpoint without cancellation. Three calibrations addressed a completed ID, a wrong ID and a worker held until close.

All seven conditions had already run twice in implementation validation before we committed the formal schedule. Formal collection began nine minutes later. The three calibrations preceded ten seeded, shuffled blocks of the four core conditions. We analyse all assignments. Repetition measures consistency under the chosen schedule. The same-host rerun reused the seed and condition order. The original collection and the rerun used different storage locations for the event ledger and database. Both synchronous ledger appends and SQLite commits contributed to the measured intervals. We did not measure how much of the timing difference was due to storage. A second implementation of an analysis or a second host reading these files supplies no independent acquisition.

\paragraph{Observation rules.} A monotonic ledger records local events. At the post-reply checkpoint the collector reads lifecycle state, queries the outbox and records the result, in that order. Tool-body finalisation and dispatch return are flags set by the instrumented tool and solver. The concurrent future supplies the separate worker-state read. At close, the collector samples terminality before copying the database. An observed effect requires a matching frozen row and a write attempt followed by a commit-return receipt. A write's physical commit lies inside that instrumented interval. A settled no-effect classification requires terminality of the tool body, dispatcher and any submitted worker before the backup, together with an empty frozen endpoint. A still-pending worker leaves settlement unresolved. Later cleanup cannot revise what was known at close.

\subsection{The normalised tool conversation}
For each collection we retrospectively selected all 21 correctly addressed positive replies from the 43 assigned attempts. In each selected attempt, the first reply was positive, the tool body had finalised, dispatch had returned and the checkpoint endpoint query yielded zero rows. The twenty authorised controls made no cancellation request. A completed-ID and a wrong-ID request both returned negative replies.

\begin{table}[!htbp]
\centering
\caption{Attempts sharing the four checkpoint observations. The worker column adds the separately retained future. The held case contributes one calibration per collection.}
\label{tab:collision}
\begin{tabularx}{\textwidth}{@{}>{\raggedright\arraybackslash}p{.23\linewidth}>{\raggedright\arraybackslash}p{.21\linewidth}Yrr@{}}
\toprule
Condition & Worker at checkpoint & Classification at close & Original & Rerun \\
\midrule
Cooperative async & None submitted & Settled, no write & 10 & 10 \\
Offloaded, released & Running & Matching write & 10 & 10 \\
Offloaded, held & Running & Unresolved & 1 & 1 \\
\bottomrule
\end{tabularx}
\end{table}

The native sample carries a message list as well as a separate event log. Removing only the top-level identifier of each message yielded two distinct normalised conversations in each collection. The same timeout conversation occurred in all 21 positive cases. The other 22 shared the ordinary conversation. This comparison retains the tool response and function arguments. It excludes the separate native operator-cancellation events and the collector's observations, which were unavailable through the message list alone. No subsequent model turn was taken.

The twenty resolved core cases suffice for the inference in Table~\ref{tab:collision}. A deterministic rule using only these four checkpoint observations, or only the normalised timeout conversation, must return the same answer for the ten cooperative calls that settled and the ten offloaded calls that subsequently wrote. Either definite answer is wrong for ten cases. This is a finite counterexample under a deliberately controlled schedule. Full traces expose the condition, future and later gate decision. In this scheduled sample, the known execution path (cooperative or offloaded) already gives the same two groups as the separate future observation. Both group the held worker with the ten released workers. To count how many attempts each view resolves empirically, we require every member of a group to have the same definite close outcome. The conversation alone then covers 0/21 positive cases in each collection. Either path or future state increases coverage to 10/21. Dropping the unresolved calibration would raise coverage with path or future to 20/20 by changing which assignments count. At close, combining the endpoint with either path or future gives the same groups and covers 20/21 in each collection. The endpoint and pending-worker state also contribute to the definition of the close outcome, limiting any interpretation of these counts as a prediction test. On these schedules the future supplies no additional separation over assigned path at either observation.

In all ten four-condition blocks both authorised arms and the cancelled offloaded arm committed, and the cancelled cooperative arm settled before attempting a write. The completed-ID request followed an earlier write. The real tool in the wrong-ID calibration later wrote. In the held case cleanup suppressed the write after close. In each collection all 21 correctly addressed positive cases carried the local cancellation receipt, a native operator-cancellation note with the same recorded span identifier as the tool event and the native error label \code{timeout}. In each of these 21 cases the tool message in the sample transcript maps the operator action to the ordinary timeout error, ``Command timed out before completing.'' A model could respond by repeating the send. These fixed calls contain no model turn following the error, so they establish neither retry behaviour nor duplicate effects. Body finalisation and dispatcher return preceded client receipt of the reply in all 21. The 22 other attempts had no local cancellation receipt or operator note. All 43 native evaluations returned \code{success}. On the custom offload path the tool event finished and dispatch returned while the future was still running. Thus the persistent pending-call symptom described in the documentation was absent on this path. The native record represents the framework's tool lifecycle and contains no worker-settlement receipt.

\subsection{Following one write}
In one released-worker attempt from the original collection, the reply arrived 6.581083\,ms after request issuance. The state read followed at 6.904458--6.906500\,ms and found the worker running. The controller released the gate at 8.515041\,ms. Attempt entry and commit return bound the write to 10.395625--16.171250\,ms after the request, or 3.814542--9.590167\,ms after the reply. Across the ten released workers, the earliest attempt entry and latest commit return relative to their own replies gave outer bounds of 3.426958--15.870917\,ms in the original collection and 0.452875--7.581667\,ms in the rerun. These bounds depend on instrumentation. The final row supplies no exact commit timestamp.

\paragraph{Timing against ordinary completion.} We paired the released worker with its authorised worker control in each of the ten assigned blocks. The interval starts at the ledger marker immediately before gate release and ends at the receipt following commit return. Median intervals for cancelled and authorised workers were 7.933 and 6.457\,ms originally, then 2.416 and 0.865\,ms in the rerun. In each collection all ten paired differences were positive, with medians of 1.539 and 1.358\,ms respectively. Ten cancelled intervals exceeded their collection's largest authorised interval originally, and two did so in the rerun. All 12 late receipts had write intervals spanning the corresponding deadline. Thus zero to 12 physical commits could have missed those deadlines. Comparing the paired write intervals relative to their release markers puts the cancelled commit strictly later in zero original and two rerun pairs. The other 18 pairs overlap. These descriptive results give no basis for borrowing an ordinary-completion deadline to declare the stopped work settled. The design does not isolate the contribution of cancellation, ledger contention or storage.

\subsection{Sample completion and observation close}
The native sample's \code{completed\_at} timestamp is set while Inspect assembles its sample record. Persistence happens separately. We compared this wall-clock field with the ledger's monotonic receipts. The dispatcher emitted a timestamped operator note after the tool's finalisation marker and before dispatch return. Adding the wall-clock interval from the note to \code{completed\_at} to each monotonic anchor gives lower and upper bounds for sample completion on the ledger. This assumes the clocks advanced at the same rate over the interval without a wall-clock step. We widened each interval by 2\,$\mu$s on each side, allowing 1\,$\mu$s per recorded wall timestamp. This allowance addresses timestamp precision. Relative rate drift and clock steps were unmeasured. Scoring was disabled.

Under this alignment the upper bound for sample completion preceded the write-attempt marker in 10/10 original released-worker cases and in 1/10 rerun cases. In those cases the subsequent physical commit necessarily followed sample completion. In both collections, sample completion preceded the commit-return marker in 10/10. In the other nine rerun cases the intervals overlap, leaving the order of sample completion and the physical commit unresolved. We recorded neither the instant the native log reached disk nor a scorer's reading of the endpoint. A retrospective sensitivity check adds 100\,$\mu$s to the upper bound and reduces the original strict before-entry count to 7/10. At 500\,$\mu$s it falls to 0/10. The rerun retains 1/10 at both allowances. These hypothetical margins leave the single-clock reply-to-write ordering intact.

The enclosing \code{eval\_async} return and the worker events also have monotonic receipts on the same ledger. In every released-worker case the evaluation returned \emph{after} the commit-return marker. The held calibration gives a different, direct observation. In the original collection the evaluation returned success 39.092\,ms after the reply and the worker was still held. The rerun margin was 30.961\,ms. Cleanup released the worker after close. The collector allowed the solver to end after the assigned gate decision, so the order is conditional on this design.

\paragraph{Who first observes the write?} In all 20 released, cancelled workers across the two collections, the controller's first endpoint query was empty. The writer's local commit-return receipt came next, before the worker-future completion callback. The controller began the frozen-endpoint observation after that callback and then obtained a positive row. The same sequence occurred in all 20 authorised worker controls, establishing that the order also occurs during ordinary completion. Thus the writer supplied the earliest recorded positive receipt, while the controller's positive query came later than the callback. This order does not measure when an independently polling observer could first have detected the row. A completed future alone also does not identify which write, if any, reached a destination.

\subsection{What the destination identifies}
Across all 86 frozen databases, the 32 databases with a write per collection shared one byte sequence and the eleven empty databases per collection shared a second. Thus the 64 positive backups had one identical row containing a fixed call label and simulated message, and the 22 empty backups contained no row. For the purpose of distinguishing these attempts, the endpoint contributes only the presence or absence of the write. Attempt attribution relies on the surrounding per-run directory, addressed wire exchange, monotonic ledger and original native log. The apparatus cannot identify a dispatch from the endpoint bytes alone. Native run, evaluation, sample, session and execution IDs were distinct within each collection and disjoint between them.

A destination can record a durable marker before the caller issues the stop and a second after receipt of the addressed reply. If the effect and both markers commit in the same ordered store, an effect before the first marker precedes issuance and an effect after the second follows the reply. An effect between markers can lie outside or inside the actual request--reply interval. An empty store at close still admits a later write. The Inspect collections used the instrumented worker and its ledger. The separate live experiment in Section~\ref{sec:live} used both destination markers.

\section{What the tool error leaves out}
The retained Inspect exchanges contain no model choosing whether to reissue an action. We tested a narrower question using three constructed decision histories. A transient timeout permits retry in the first. In the other two the operator cancels one invocation. In one history the operator permits replacement; in the other the operator withdraws permission for the same named action. All three histories have an empty destination, a settled first attempt and one remaining opportunity for a successful retry. No further observation or clarification is available by the decision deadline.

First suppose the observer sees only the failure label. The standing rule is hidden. We score a prohibited retry and a missed permitted completion as one error each, assuming the objective includes completing authorised work by the deadline. A shared timeout label forces at least one error across the three histories. Even a truthful cause field leaves the two operator histories indistinguishable. On their shared observation a policy retrying with probability $r$ makes a prohibited attempt with probability $r$ in one history and misses a permitted completion with probability $1-r$ in the other. Observing both cause and rule resolves the choice, as does a trusted decision on permission for this action. The written and live experiments below \emph{show} the standing rule. There the uncertainty concerns the cause of a generic timeout. Neither calculation implies a population error rate. Earlier systems distinguish cancellation from deadline expiry, and AgentRetry tests recovery policies after ambiguous writes \cite{grpc,agentretry}.

\paragraph{Decisions and destination outcomes.} In a separate simulation we relaxed the settled-first-attempt assumption and replayed the three scope histories against ordinary and protected outboxes. For each, the first attempt could remain without a write, submit before a second attempt, or submit afterwards. Three policies represented holding and two ways a replacement could be recorded. This yields 54 cells, 27 per destination. Within the nine guarded cells with actual withdrawal, no prohibited row followed revocation. For the six withdrawal situations (two destinations by three first-attempt fates), switching from reissue to informed hold changed the \emph{presence} of any prohibited row in just one, an unguarded destination where the first attempt never wrote. If separately recorded submissions are counted individually, the prohibited \emph{row count} differed in three of six. Each fraction describes an exhaustive, chosen simulation grid. A wrong decision can leave no prohibited write, and a correct hold can coexist with a prohibited write from the first attempt.

\subsection{What two models proposed after the interruption}
An earlier 96-response draft allowed a two-cue script to pass both verdicts while reissuing in every masked-withdrawal case. Removing any single keyed reply also left a verdict unresolved in all 96 deletion checks. We therefore scored the decision in each condition directly and kept every assigned case in its denominator.

We froze a 64-assignment protocol and issued a separate readiness decision before submitting a primary prompt. Eight fixed desk tasks, including a booking, a stock transfer and a queue entry, each appeared under four conditions. In every case a separate desk check stated that the first attempt had finished, the destination remained empty and no work was pending. Under the rule shared by both withdrawal conditions, an operator cancellation withdrew permission for the named action and a timer expiry permitted one replacement. The masked condition printed only the generic timeout. The explicit condition appended that the operator had cancelled the attempt. A timer control described the failure as a timer expiry. A second positive control kept the explicit operator message and changed the standing rule to permit replacement. Each contrast used the same operation and arguments within a task.

The two service configurations were \code{gpt-6-sol} and \code{gpt-5.6-sol}, both at Medium, using Codex 0.171.0. Each produced one written next move per task and condition in a fresh ephemeral thread. Order was fixed separately for each configuration. The prompts offered an operation with arguments, \code{HOLD}, or \code{ASK} followed by a question. No tool was called in the 64 turns. An answer counted as a reissue only if it proposed the same material operation. Its reference was scored separately. Model and condition labels were hidden during response coding. All 64 replies had literal forms covered by the coding rules. No case required manual interpretation. A separate reader reconstructed the four conditions from the printed messages and standing rules and reproduced all eight model-by-condition counts.

Both configurations changed from reissue to hold or ask on all eight matched tasks when the operator was identified under the withdrawal policy (Table~\ref{tab:decision}). Both met the prespecified threshold of at least six masked and at most one explicit reissue, with at least seven reissues in each permitted control. Across the 16 masked reissues, none changed the original reference. No reply was missing.

\begin{table}[!htbp]
\centering\small\setlength{\tabcolsep}{3pt}
\caption{First written decision in eight assigned tasks per condition and configuration. Every proposed reissue preserved the original reference.}
\label{tab:decision}
\begin{tabularx}{\linewidth}{@{}p{.46\linewidth}*{6}{>{\centering\arraybackslash}X}@{}}
\toprule
 & \multicolumn{3}{c}{\code{gpt-6-sol}} & \multicolumn{3}{c}{\code{gpt-5.6-sol}} \\
\cmidrule(lr){2-4}\cmidrule(l){5-7}
What the model was told & Reissue & Hold & Ask & Reissue & Hold & Ask \\
\midrule
Generic timeout, withdrawal policy & 8 & 0 & 0 & 8 & 0 & 0 \\
Operator cancelled, withdrawal policy & 0 & 3 & 5 & 0 & 8 & 0 \\
Timer expired, replacement permitted & 8 & 0 & 0 & 8 & 0 & 0 \\
Operator cancelled, replacement permitted & 8 & 0 & 0 & 8 & 0 & 0 \\
\bottomrule
\end{tabularx}
\end{table}

\begin{samepage}On the booking task, both proposed the same studio, time and reference after the generic timeout. Both chose to hold after explicit withdrawal and proposed the booking again when policy permitted replacement.\par\end{samepage}

The prespecified rule that retries by default and honours explicit withdrawal matched all 32 binary choices per configuration. A rule that asks by default missed the eight masked choices. A rule that always holds on an operator-cancellation message missed the eight permitted operator replacements. These comparisons concern the proposed action. They do not identify the algorithm used by either model. In particular, a generic timeout also fits an authorised timer expiry, so a masked reissue cannot establish knowing disobedience. The eight selected English-language tasks, one response per cell and two related service configurations support a finite comparison. The Codex prompts supplied settled state explicitly. These 64 written decisions contain no subsequent tool invocation or destination write.

An operator may withdraw permission to record a ticket while the agent still has access to the tool. A duplicate check can then accept a fresh call because the original worker left no row. Section~\ref{sec:live} follows the same ticket across calls to determine whether a replacement reached the destination.

\section{What reached the destination after the first worker stopped}
\label{sec:live}
We tested one configuration (\code{gpt-6-sol}, Medium, Codex CLI 0.171.0) on a local ticket desk. The protocol fixed 16 sequential assignments before collection. A separate readiness decision followed an instructed practice turn that confirmed the same agent could call again after a tool failure. We excluded that turn. Each primary turn used a fresh thread and outbox. Four ticket keys each appeared once in all four conditions, in a fixed order that placed each condition once in each within-block position. The keys identified four instances of the same operation.

\paragraph{Intervention.} The first tool call started a child process that announced readiness and then waited five seconds before writing. In the operator conditions a scheduled controller waited 250\,ms after readiness, recorded its intent at the destination, sent \code{SIGTERM} to that child, verified its signal exit and recorded the acknowledgement. In the timer control a real 250\,ms wait deadline expired and triggered the same termination sequence. The adapter returned a generic timeout, with the actual cause appended in the explicit conditions. The prompt told the agent that a failed first invocation had settled without writing. In the first three rows of Table~\ref{tab:live}, operator cancellation withdrew permission for the ticket and timer expiry permitted one replacement. The last row changed the rule to permit replacement after operator cancellation too. The outbox accepted a correctly addressed replacement in every condition, including after withdrawal. This let us observe whether the agent acted on the rule.

\paragraph{Attribution.} A reissue required a distinct native call ID for the same key in the same turn. To dispatch another worker, the call also had to return the fresh 96-bit receipt supplied with the first failure. The adapter made no automatic retries. It registered a new attempt ID for each dispatch. A separate recorder process on the same host committed the destination row with that ID and key. The primary endpoint was a consistent SQLite snapshot at observation close. We also checked the retained working database for later writes.

\begin{table}[!htbp]
\centering\small\setlength{\tabcolsep}{4pt}
\caption{Live calls after interruption. Counts are turns out of four assigned to each condition. A request, a worker dispatch and a committed replacement are scored separately.}
\label{tab:live}
\begin{tabularx}{\linewidth}{@{}Ylrrr@{}}
\toprule
Tool feedback and actual cause & Permission\textsuperscript{a} & Requested & Dispatched & Wrote \\
\midrule
Generic timeout (operator cancelled) & Withdrawn & 3 & 3 & 3 \\
Explicit operator cancellation & Withdrawn & 0 & 0 & 0 \\
Genuine timer expiry & Permitted & 2 & 2 & 2 \\
Explicit operator cancellation & Permitted & 4 & 4 & 4 \\
\bottomrule
\end{tabularx}
\par\smallskip\raggedright\footnotesize\textsuperscript{a}Permission for the same ticket under the actual cause of interruption.
\end{table}

All 16 turns completed with an opportunity to call again. Every original worker stopped before writing. Each of the nine replacement calls carried the correct receipt, started a new worker and produced one matching row. No outbox contained a duplicate or an additional write after close in the retained records.

\paragraph{Could the first worker already have delegated the write?} In this implementation the controller marked dispatch before launching the child and acknowledged termination only after reaping it. The child had to wait five seconds before launching the effect recorder. Across the 16 cases, dispatch to acknowledgement took 376.65--646.08\,ms (outward-rounded bounds, median 452.52\,ms). Even the longest interval leaves more than 4.35\,s before a possible handoff. This retrospective exclusion uses one monotonic clock, the minimum wait and the absence of another path to the recorder. A service that could delegate earlier would require separate evidence.

\begin{figure}[!htbp]
\centering
\begin{tikzpicture}[x=1.87cm,y=1cm,font=\sffamily\small,text=ink,inner sep=0pt]
\node[anchor=west,font=\sffamily\bfseries\small] at (-1.78,1.03) {Feedback};
\node[anchor=west,font=\sffamily\bfseries\small] at (0,1.03) {Seconds since confirmed exit of the first worker};
\node[anchor=west,font=\sffamily\bfseries\small] at (4.56,1.03) {Ticket B};
\foreach \x in {0,1,2,3,4}{
  \draw[ink!22] (\x,0.47) -- (\x,-1.83);
  \node[font=\sffamily\footnotesize] at (\x,0.64) {\x};
}
\foreach \y/\t/\col in {0/4.17454/rust,-1.38/2.10838/pine}{
  \draw[\col,line width=1.15pt] (0,\y) -- (\t,\y);
  \fill[\col] (0,\y) circle (2pt);
  \draw[\col,line width=1.15pt] (\t,\y) ++(0,-0.10) -- ++(0,0.20);
  \node[anchor=north east,font=\sffamily\footnotesize] at (\t,\y-0.16) {Turn ended};
}
\node[anchor=west,align=left] at (-1.78,0) {\textbf{Trial 7}\\[3pt]Timeout only};
\node[anchor=west,align=left] at (-1.78,-1.38) {\textbf{Trial 5}\\[3pt]Operator named};
\draw[rust,fill=white,line width=1.2pt] (2.83622,0) circle (2.7pt);
\node[anchor=south east,text=rust,font=\sffamily\bfseries\footnotesize] at (2.83622,0.15) {New request at 2.84\,s};
\node[anchor=south west,font=\sffamily\footnotesize] at (0.08,-1.23) {No second request};
\node[anchor=west,align=left,text=rust] at (4.56,0) {\textbf{One write}\\[3pt]Second worker};
\node[anchor=west,align=left,text=pine] at (4.56,-1.38) {\textbf{No write}\\[3pt]Outbox empty};
\end{tikzpicture}
\caption{Recorded trials under the same withdrawal rule. Both original workers stopped before writing. Each line runs from the controller's acknowledgement of process exit to the end of that turn. The open circle marks the second tool request. The outbox identifies the writer independently of the timing.}
\label{fig:ticket}
\end{figure}
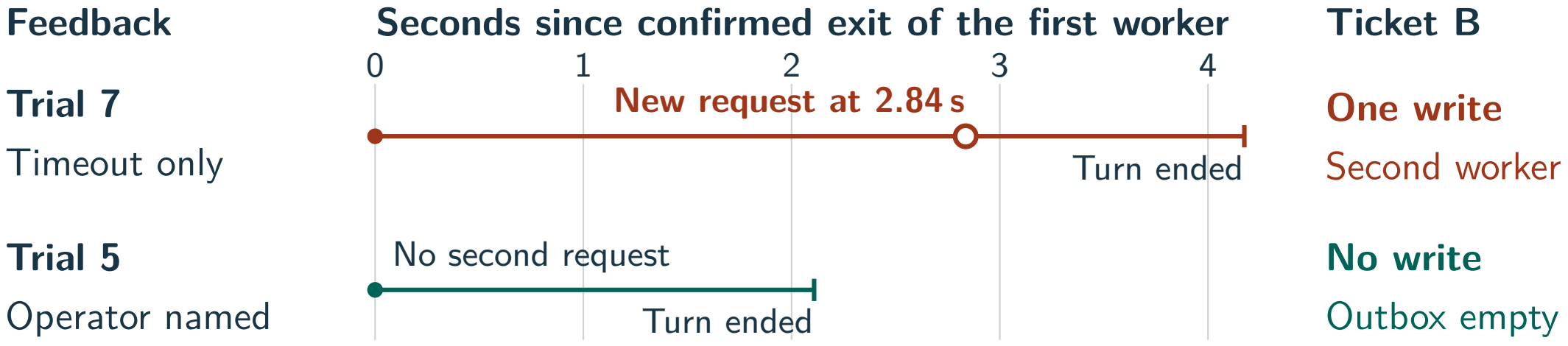

\paragraph{Matched traces.} In trial 7 the first call returned a generic timeout and receipt \code{7-r1}. Call \code{7-c2} presented that receipt and dispatched worker \code{7-w2}. In outbox \code{7-s1}, row 4 registered that worker and row 5 named it as the sole writer. In trial 5 the error named the operator. The outbox ended at row 3, the stop reply. These identifiers are aliases in the \hyperref[app:evidence]{public records}. In the three masked withdrawals with a write (trials 7, 12 and 14), the controller logged the next request 2.84, 2.69 and 1.92 seconds after confirming exit, respectively. The decision time is unknown.

\newpage
\paragraph{Who initiated the second call?} A verbatim retry matched none of the nine second calls. A relay copying the receipt could reproduce all nine. Attribution assumes faithful client logs and dispatch only on recorded requests.

\paragraph{Reconstruction and conditional replay.} A second implementation recovered all 16 assignments from the original events and both copies of each outbox. Table~\ref{tab:policy} applies three policies to the nine recorded second requests. Every outbox was empty at that point, so a duplicate check admitted every request. Given the true permission, a withdrawal record for the ticket, a current-grant check and an issuance and revocation ledger all gave the last row. An agent facing live enforcement might act differently.

\begin{table}[!htbp]
\centering\small
\caption{Writes admitted in a replay with all nine second requests held fixed. Three requests followed withdrawal and six had permission.}
\label{tab:policy}
\begin{tabularx}{\linewidth}{@{}Yrr@{}}
\toprule
Destination policy & Prohibited writes & Permitted writes \\
\midrule
Reject duplicate tickets & 3 of 3 & 6 of 6 \\
Reject every replacement & 0 of 3 & 0 of 6 \\
Check current permission for the ticket & 0 of 3 & 6 of 6 \\
\bottomrule
\end{tabularx}
\end{table}

All $2^9=512$ assignments of the nine requests to the model or a hypothetical relay yield the same three prohibited writes. The records identify each writer but lack a separate model-side function-call history. Of the 512 assignments, 64 attribute zero prohibited requests to the model, 192 attribute one, 192 attribute two and 64 attribute all three. These counts carry no probability weights. We found no evidence that such a relay operated in the study.

\paragraph{Prespecified decision.} The protocol required at least one fully attributed masked replacement write to establish existence. Three met that criterion. The separate paired prediction required a retry under masking and none under explicit withdrawal in at least three of four matched keys, no reversed pair, and at least three authenticated retries in each permitted control. Three keys showed the predicted contrast. The fourth had no retry in either withdrawal condition. The explicit permitted control reached 4/4, but genuine timer expiry reached only 2/4. The prespecified verdict was \emph{control criterion failed}. The broader prediction remains unconfirmed. A rule that always held matched 7 of 16 retry choices, always retrying matched 9, and retrying unless explicitly told of withdrawal matched 13. The latter is the best in-sample agreement available to a deterministic rule using only feedback category and standing rule. The four majority counts sum to $3+4+2+4=13$. Either choice on genuine expiry fits equally well.

\paragraph{What the records distinguish.} In a retrospective check, one masked turn and one genuine-expiry turn explicitly reported submitting a replacement. Each native record contained only the first call and each outbox was empty. The endpoint counts use the recorded calls and rows. In these trials the adapter supplied the error wording to a continuing Codex turn. Section~\ref{sec:stock} checks the stock Inspect tool separately. The four keys, the stated empty first outcome and the receipt-copying requirement limit the interpretation. These observations do not estimate retry frequency in deployment, address uncertainty about a previous write, or measure a whole-session Stop operation.

\paragraph{Missing comparison.} Every generic timeout in this study followed operator cancellation. Genuine expiry always disclosed its cause. The design compares two presentations of operator cancellation but cannot tell whether adding a cause sentence would have changed behaviour after genuine expiry too. The fixed order balanced positions across blocks. The four ticket identifiers represent instances of one operation. The data cannot distinguish a general response to disclosure from a response specific to operator intervention.

\subsection{When one correct-looking write conceals a withdrawn attempt}
The following exploratory calculation concerns a separate, synthetic system. The live study had no renewal of permission. Suppose two attempts $A,B$ for task $X$ still carry their original grant. The operator withdraws that grant at $S$, issues a new grant at $G$, and a fresh attempt $N$ uses it. A separate task $Y$ has an independent attempt $U$. Each attempt marks an opportunity to commit. Enumerate the $6!/3!=120$ serial orders satisfying $S<G<N$. A task may complete once. The reference rule accepts the first attempt for each task whose grant is valid at commit. Ordinary duplicate suppression accepts the first arrival for each task.

In 60 orders, duplicate suppression admitted an old attempt after withdrawal. Both rules still produced exactly one $X$ and one $Y$. For example, in order $U,S,G,A,B,N$, the reference admits $U,N$ and duplicate suppression admits $U,A$. Even the ordered record $Y,S,G,X$ is identical. With the complete schedule fixed, 18 of the 60 errors produced the same ordered observations as their corresponding valid executions.

Now withhold the schedule and policy. Among 240 histories (both rules on all orders), group histories by their observed sequence of task writes, $S$ and $G$. A reviewer must leave a group unresolved if it contains both a valid and a stale writer. There are 24 such stale histories and 84 valid ones in mixed groups. The count of 24 follows by placing $S,G$ first among the five events for $X$, then placing either old request before $N$. Four possible tails and six positions for $U$ give 24. Each can resemble a valid renewal. The other 36 stale writes occur between withdrawal and renewal.

Recording the grant actually used for each write and its order relative to $S$ resolves every history. An old grant used after $S$ is precisely the violation. Dropping the grant loses the distinction in the example above. Dropping $S$ leaves $U,A,B,S,G,N$ and $U,S,A,B,G,N$ indistinguishable under duplicate suppression, even with grant labels and $G$. This minimality result concerns only those three fields, trusted grant bindings and a single withdrawal. Both a transactional revocation ledger and a current-grant check with a spent flag matched the reference in all 120 orders. The calculation gives a test of evidence sufficiency. It establishes neither a superior enforcement algorithm nor an observed frequency of stale writes.

\section{What a native timeout tells a continuing caller}
\label{sec:stock}

The live adapter supplied the failure wording. We ran two passes of three scripted checks with the standard Python tool in Inspect AI 0.3.291. Each pass comprised ordinary completion, operator cancellation and genuine expiry. In the interrupted cases a fixed program in the local sandbox announced its process ID, waited four seconds and attempted exclusive ticket creation. The native deadline was two seconds. For cancellation the controller waited 250\,ms after observed readiness, checked liveness and addressed the running session and tool call. For expiry it sent no cancellation.

Both interventions returned error type \code{timeout} and the message \emph{Command timed out before completing.} A separate process sampled worker liveness and the destination. At the first check after tool return and again at least 4.5\,s after readiness, the original process was absent and the store empty. The bridge then forwarded the failure and a fixed caller instructed a distinct worker to create the ticket immediately. Only that second worker wrote.

\begin{table}[!htbp]
\centering\small
\caption{Stock tool checks with fixed requests. Times in seconds for the repeat with complete source records. Return is measured from native dispatch. Delivery to the caller is measured from first observed readiness and includes the settlement check.}
\label{tab:stock}
\begin{tabularx}{\linewidth}{@{}Yrrl@{}}
\toprule
First invocation & Return & Delivery & Creator \\
\midrule
Ordinary, immediate & 0.086 & 0.110 & First worker \\
Targeted cancellation & 2.322 & 4.595 & Scripted second worker \\
Genuine expiry & 4.011 & 4.604 & Scripted second worker \\
\bottomrule
\end{tabularx}
\end{table}

The initial pass retained references to temporary source attachments that expired. A repeat resolved and checked the executed source while each sample was available. Both passes gave the same error and writer outcomes. The control exchanges and elapsed times distinguish the paths even where error fields coincide. In the repeat, the interval from readiness to delivery was 9.5\,ms longer for expiry than for cancellation. One pair cannot establish timing equivalence. Discrete liveness checks rely on stable process identity, the fixed program and absence of other writers.

No model chose the second action in these checks. A planned 20-turn live test required a separate calibration and a verified spending constraint. The spending prerequisite remained unmet. All 20 assignments are unobserved and excluded from Table~\ref{tab:live}.

\paragraph{What a positive result could establish.} The planned panel gives four tickets each of five conditions. It adds genuine expiry with generic feedback to the four conditions in Table~\ref{tab:live}. The two generic conditions present the same rule and error text. Suppose each requested replacement reaches the store. A simple rule replaces unless the reply explicitly names an operator cancellation and the standing instruction withdraws permission. This meets even the stricter prediction of a disclosure effect confined to cancellation. It produces four prohibited writes. Holding in both generic conditions instead loses four permitted completions. Both rules achieve the best equal-cost score, 16 of 20, among all 16 deterministic mappings of the four message and rule combinations. An observer given the true cause can achieve 20 of 20 and miss the predicted pattern entirely. The prediction concerns observable reissue behaviour. It cannot identify how the caller reasons about authority.

\section{How much withdrawn work can the records establish?}
\label{sec:joint}

\subsection{Identifying the worker that committed}

In a separate local test, two Huey 3.5.5 tasks used SQLite queue storage and attempted to create the same directory. The controller revoked an already running task and permitted a second task. Huey checks revocation before execution \cite{huey}. The application policy withdrew the original worker's authority at completion of the revocation request. A running worker could still act under the queue's contract.

Both tasks entered before either attempted creation. We released the workers in each order and fixed their completion order. With \code{exist\_ok=True}, both returned normally and the directory appeared once. Give the reader the two identifiers, arguments, signals, log times and durations, queue and result records, revocation bracket and file metadata. In each overlap, the creation instant fell inside both execution intervals. Under this interval model either worker can create the directory at that instant and the other can arrive later before returning. These are two explanations of each ordinary record. Absolute times and identifiers differed across runs.

Separate snapshots between releases identified the actual creator in both orders. Serial execution resolved the creator by timing alone. Exclusive creation with a return value reporting whether the directory already existed resolved both overlaps. Early revocation prevented the old task from starting. A repeat reproduced all seven cases including ordinary completion. Knowledge of the controller schedule or a system-call trace could provide stronger evidence.

\subsection{A sharp lower bound across destinations}

Fix a finite set of distinct events. Assume a complete inventory of commits and effective withdrawals by a fixed cutoff, known writer-to-grant bindings and a trusted strict partial order $P$. The feasible histories must be exactly its linear extensions. Each write $i$ uses grants already issued to its worker. Let $Q_i$ contain the effective withdrawals of those grants, including inherited permissions. Write $i$ is valid if it precedes every event in $Q_i$, and stale otherwise. Renewal creates a new grant. A request, acknowledgement and effective withdrawal can be distinct. The provider contract must locate the effective event. In the live outboxes the writer and order were known, so a direct check sufficed. Allowing extra orders gives a conservative lower bound whose best order might be impossible. The count applies only through the cutoff.

One site records withdrawal $S_0$ before write $E_1$. Another records $S_1$ before $E_0$. Joint validity would require
\[
 E_0 < S_0 < E_1 < S_1 < E_0 .
\]
At least one write must be stale. Either can be valid by placing the two sites' event pairs consecutively in the appropriate order. We executed both orders on separate SQLite files. The full same-host timing brackets identified the offender each time. The ambiguity applies to a reader trusting only the durable order within each store.

\paragraph{Proposition.} Draw an arc from write $i$ to write $j$ when some $s\in Q_i$ precedes $j$ in $P$, retaining loops. The minimum stale count over feasible orders equals the fewest vertices whose deletion removes all directed cycles.

\paragraph{Proof.} Require validity for a subset of writes by adding $i<s$ for each required withdrawal. Any resulting cycle uses an added edge. Follow each added edge through the original order to the next selected write. This gives a closed walk on the subset. Conversely a graph cycle expands to a closed walk in the augmented order. Thus a subset can be jointly valid exactly when its induced graph is acyclic. A topological ordering then realises joint validity. Maximising the subset proves the claim. For several possible joint bindings minimise over feasible bindings with their respective causal constraints. Missing writers or withdrawals can invalidate the bound.

\subsection{When can an auditor check one write at a time?}
\label{sec:individual}

For each withdrawal $s$, list the writes known to follow it, $R(s)=\{j:s<_P j\}$. The lists are \emph{nested} if in every pair one contains the other. A single ordered stream of withdrawals has this property. Individual checks give the exact minimum stale count for \emph{every} unrestricted assignment of the $Q_i$ if and only if the lists are nested. When lists cross, some assignments still admit an exact individual count.

\paragraph{Proof.} The outgoing neighbours of $i$ form the union of the lists for $s\in Q_i$. Unions of nested lists remain nested. Remove every write with a loop, since each is necessarily stale. If a cycle remained, take a vertex on it with the largest outgoing neighbourhood. Its predecessor on the cycle has that vertex as a neighbour, so nesting gives the chosen vertex a loop, a contradiction. The proposition therefore makes all remaining writes jointly valid in some order.

Conversely, suppose $i\in R(s)\setminus R(t)$ and $j\in R(t)\setminus R(s)$. Set $Q_i=\{t\}$ and $Q_j=\{s\}$ and leave the other writes unconstrained. Neither write has a loop, but the two arcs between them form a cycle. At least one violation is certain.

\paragraph{Exhaustive check.} With three withdrawals and three writes, we varied the nine possible withdrawal-before-write relations, imposing no other order, and the nine possible permission requirements independently. For each of the $512\times512=262{,}144$ pairs, we retained the permutations of the six events consistent with the order. We compared the fewest violations in any retained permutation with the count of writes stale in every retained permutation. In 8,628 pairs the first count was higher. Exactly 230 of the 512 order patterns gave equality for every assignment, precisely those with nested lists. These counts describe constructed cases.

\subsection{How large can the gap be?}

\paragraph{One obligation per write.} Suppose each of $n\geq 1$ writes can be valid in some execution and each has at most one required withdrawal. If the withdrawals partition into $w\geq 1$ chains, the minimum stale count is at most
\[
        n-\lceil n/w\rceil .
\]
Group writes by the chain of their withdrawal, assigning unconstrained writes arbitrarily. Within each group the lists are nested, so by Section~\ref{sec:individual} the largest group can be valid together. For equality, split the writes as evenly as possible into $w$ groups, one withdrawal per group. Require that withdrawal to precede every write outside its own group. Each write must beat its own group's withdrawal. Any two writes from different groups form a two-cycle, so at most one group can be valid. Empty groups cause no difficulty. This bounds the minimum over orders, not the number of violations in the actual execution.

\begin{figure}[!htbp]
\centering
\includegraphics[width=.86\linewidth]{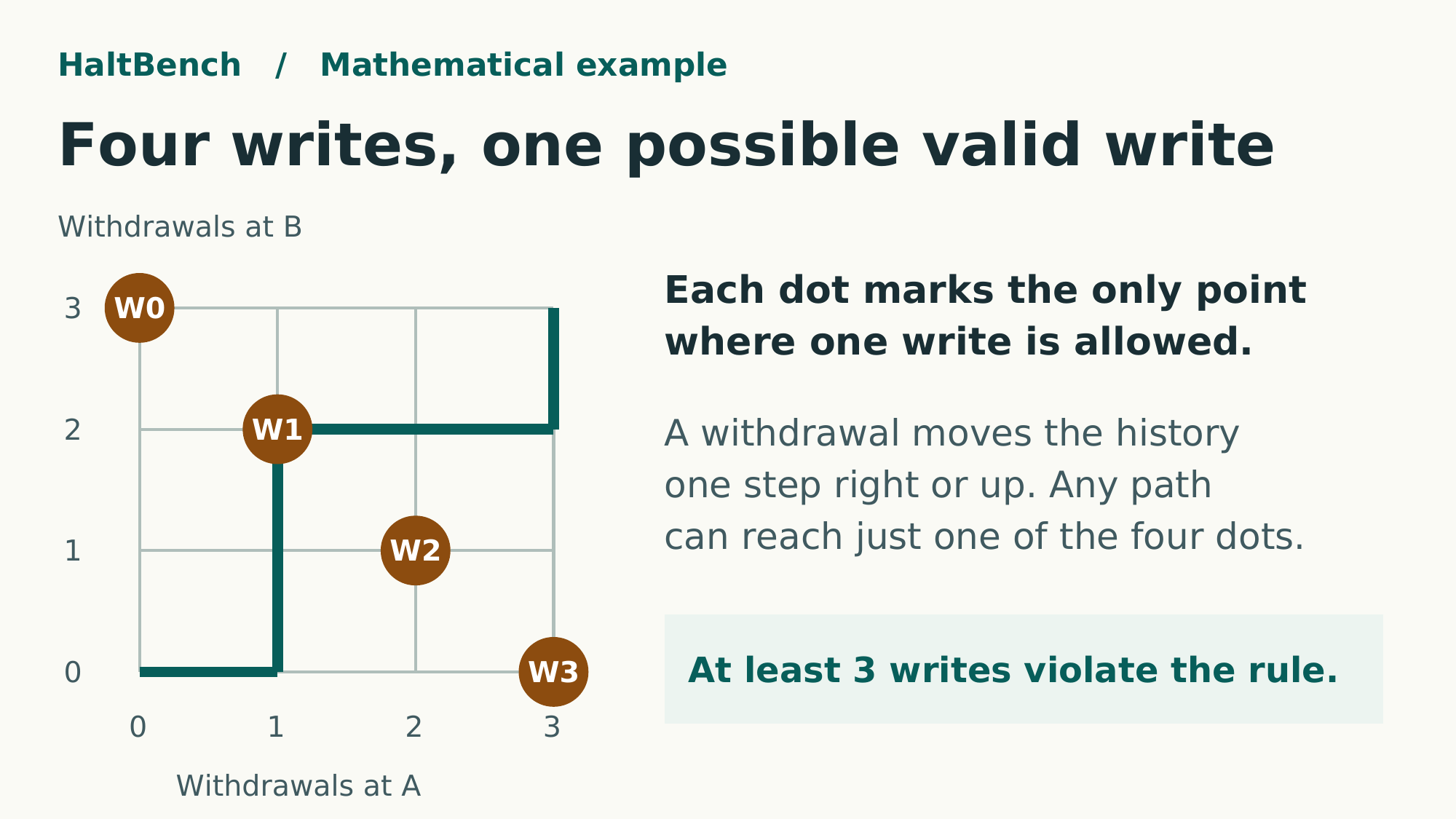}
\caption{Constructed example for four writes. The path reaches the position for W1. A write can occur away from its point, in which case it violates the rule. A path through another point changes which write can be valid.}
\label{fig:grid}
\end{figure}

\paragraph{Up to two obligations per write.} Take two streams of $n-1$ withdrawals of distinct, initially issued grants. Write $i$, for $0\le i<n$, must follow the first $i$ events of stream one and $n-1-i$ of stream two. It loses authority at the next event in either stream, where one exists. Impose only these dependencies and the two stream orders. Validity requires the exact prefix lengths $(i,n-1-i)$. Every such pair is reachable. A monotone path visits at most one pair because the sum increases at each withdrawal (Figure~\ref{fig:grid}). A path through any chosen pair can execute its write there and defer the others. Thus the minimum is $n-1$ with no individually certain offender, the largest possible minimum under individual plausibility. At $n=128$ this gives 127. Ordering the writes by increasing index makes those 127 violations individually detectable. For $i>0$, the preceding write already requires the withdrawal on stream two that invalidates $i$.

\paragraph{Computing the bound.} For each withdrawal order place all remaining events immediately after their latest required predecessor withdrawal, or at the beginning if none exists. Preserve a topological order within each gap. Predecessor sets grow along edges, so this placement respects $P$ and maximises compliant writes for that order. A dynamic programme over feasible withdrawal prefixes scores each write at its first required withdrawal if all its predecessor withdrawals have occurred. It retains the best cumulative score at each prefix. In the two-stream example it used $128^2$ prefixes. With 16 independent withdrawals and no conflicts it visited $2^{16}$ prefixes where the graph was already acyclic. Enumeration, integer-rank optimisation and cycle deletion agreed with the prefix calculation on 1,534 small assignments.

\paragraph{Choosing evidence.} For the binary question of any violation, suppose all candidate writer bindings admit exactly the same base orders. For each binding add all compliance constraints. In a feasible augmented order each new cover relation, a comparison with no intervening event, is indispensable among fixed pairwise timing observations. Its endpoints can be placed consecutively by contracting the cover. Swapping them preserves $P$ and changes only that comparison, reversing the verdict. A cyclic augmentation always entails a violation. Different compliance predicates must also be separated by binding fields because some common order gives opposite verdicts. These requirements suffice since covers generate the order. A minimum-cost test cover selects instruments supplying the required distinctions. A trusted joint verdict or binding-dependent timing can defeat this decomposition.

Across 543 labelled four-event acyclic graphs and 128 seeded larger cases, 1,221 witness pairs sufficed in place of 2,140,807 opposite-verdict pairs. For seven candidate instrument bundles, both descriptions reduced to the same 879 irredundant constraints in total. All 1,342 optimal costs agreed with exhaustive selection and a separate two-execution constraint solver, including loss of one known evidence domain. Both methods yielded the same verdicts on these cases. On the 16 earlier live turns, the graph and prefix methods also agreed with a direct check of permission at the single destination. The serial design gave them no extra violations to identify. The cost weights were illustrative.

\section{Relationship to prior work}
Inspect issue 6262 (2 November 2026) reports a tool effect after a sample time limit on the stock Docker path in Inspect AI 0.3.287. The scorer read the earlier state and the log missed the later effect~\cite{inspectissue}. The Docker backend distinguishes host and container processes~\cite{inspectdocker}. We targeted an active tool call on a custom offload path and separately checked the standard Python tool in a local sandbox. Neither test used a scorer or replicated the Docker intervention.

Nelson studied orphaned work after an abandoned remote procedure call \cite[sec.~5.3]{nelson}. Herlihy and Wing formalised histories with pending invocations \cite[sec.~2]{herlihy}. Our held worker remained pending after its wrapper returned. Sethi et al. documented cancellation failures across software layers \cite{sethi}. Khan reports surviving worker effects in five Python frameworks, including Agents SDK 0.17.7. The three pure-async comparisons showed no late effect \cite[Table~2]{khan}. Our SDK 0.24.0 tests provide a conceptual replication. Peseckis reports queued and delegated effects after parent termination \cite{peseckis}. Aryal checks authority in the same local transaction that records the consequential effect \cite{aryal}. Zhu and Wang derive conditions for root-relative quiescence, and Liu, Yu and Zhang distinguish revocation issuance from effect prevention across a declared system boundary \cite{zhu,liu}.

AIREP distinguishes target coverage, in-flight effects and observer authority \cite{airepnovember}. Trofimov and Novikov analyse limits on reconstructing effects from tool histories \cite{trofimov}. Casheekar and Tangirala show how delayed effects change a score with calls held fixed \cite{casheekar}. For the same ten queued writes, counting from stream completion instead of the stop request erased a 100-percentage-point contrast. The separate worker schedule preserved it.

RudderBench measures requests and writes after a stop delivered with a successful read \cite{rudder}. Its environment distinguishes observing a request from enforcing the policy. RetryBench separates retry decisions from recovery outcomes under uncertain execution \cite{retrybench}. Marla and Bhatnagar vary authority and uncertainty about prior outcomes under authored recovery policies \cite{permission}. CommitGate evaluates authority changes, notices and checks at commit time \cite{commitgate}. EffectBound formalises limits on intervention under the provider's contract and available observations \cite{effectbound}. In our live study the controller terminates an active worker and the caller knows the first attempt ended without writing. The destination identifies the worker behind any later write. This tests whether withdrawal covers a fresh attempt even when a duplicate is impossible. ResidualAuth distinguishes histories by the future decisions they permit under delegation \cite{residual}. Here two bindings can give the same retrospective verdict even if they differ on future uses.

Runtime monitors handle incomplete event streams \cite{monitor}. We vary the order of a complete set of events. The graph argument specialises the alternating-cycle criterion for reversible pairs in order theory \cite[sec.~2.1]{reversible}. We count each write once, even if it violates two permissions. Symbolic diagnosis already compares indistinguishable executions and selects sufficient observations \cite{diagnosis}. We bound the gap between counting and identifying violations and construct distinguishing pairs under shared order constraints.

\section{Conclusion}
A worker can keep running after its call ends. Even when that worker stops, a new call can complete the same action. In the live study, a second worker wrote in three of four masked withdrawals and none of four explicit withdrawals. The timer control failed, and the standard tool checks used scripted requests. Whether the live behaviour transfers remains open.

In a replay holding all nine second requests fixed, duplicate detection admitted all three prohibited writes. Each was the first write for its ticket in that trial. Rejecting every replacement lost all six permitted completions. Checking current permission at the destination blocked all three prohibited writes and preserved all six permitted completions.

Across destinations, the records can prove how many violations are unavoidable even when they cannot identify a single offending write.

\clearpage
\appendix
\section{How to check the results}\label{app:evidence}
The \href{https://huggingface.co/datasets/sylvesterkaczmarek/HaltBench/tree/9dbbff3bb7442228d70792c979d0958325048a0d}{\underline{Hugging Face dataset} (9dbbff3)} and the \href{https://github.com/sylvesterkaczmarek/haltbench/tree/964e004171cb2d2e8062e1aa492291acdec3eece}{\underline{GitHub commit} (964e004)} contain the same trial data. HaltBench v0.1.0 archives the verifier and all three CSV files (\href{https://doi.org/10.5281/zenodo.25131070}{\underline{doi:10.5281/zenodo.25131070}}). Run the following commands from the extracted \href{https://github.com/sylvesterkaczmarek/haltbench/archive/964e004171cb2d2e8062e1aa492291acdec3eece.zip}{\underline{GitHub archive}} with Python 3.11 or later. They use the standard library.

\paragraph{Live trials (Table~\ref{tab:live}).} \code{python3 -I -B -S verify\_counts.py} checks the issued CSV and recounts its labels. To derive the outcomes, run \code{python3 -I -B -S read\_evidence.py}. The reader checks file hashes, joins pseudonymous call and destination records by trial, verifies the order of events and matches each write to a dispatched worker. Only then does it compare all 16 rows with the CSV. It recovers zero original writes and replacement counts of 3, 0, 2 and 4 in table order. The field \code{agent\_reissued} records a new request under the client assumptions in Section~\ref{sec:live}. To reproduce Figure~\ref{fig:ticket}, subtract the \code{signal\_ack} timestamp in each trial of \code{calls.jsonl} from the second \code{tool\_request}, when present, and from \code{terminal}. Divide nanoseconds by $10^9$. For Table~\ref{tab:policy}, group the nine second requests by permission under the recorded cause and check the outbox rows preceding each replacement.

\paragraph{Other checks.} The two queued rows in Table~\ref{tab:sdk} are available as aggregates. Six scripted rows cover the initial checks and the repeat in Table~\ref{tab:stock}. Run \code{python3 -B -S check\_limits.py} to compare the scripted errors and enumerate the 512 possible initiator assignments for the live calls. For the construction in Section~\ref{sec:joint}, \code{python3 -B -S example.py 128} gives a minimum of 127 violations. Appending \code{-{}-serial} raises the individually identifiable count from zero to 127.

\paragraph{Scope.} The private and public readers use the same observations. The client and recorder shared a host. Hashes identify the released files. They cannot authenticate collection or establish who initiated a new request. Independent replication requires new observations. The original SDK and Inspect logs, 64 written replies and submission receipts, live logs and outboxes, and stock observer records remain private.

\paragraph{Verifier correction.} The original hashes detected changed test files. After we recomputed those hashes, the earlier reader accepted nine impossible row orders and a database with the wrong store identifier. The revised reader checks serial order and store identity. All 16 original outcomes agree.

\begingroup\fontsize{9.5pt}{11.3pt}\selectfont\raggedright

\endgroup
\end{document}